\documentclass{article}
\usepackage{microtype}
\usepackage{graphicx}
\graphicspath{{./}}
\usepackage{booktabs}
\usepackage{array}
\newcolumntype{P}[1]{>{\raggedright\arraybackslash}p{#1}}
\usepackage{xcolor}
\usepackage[hidelinks]{hyperref}
\usepackage[preprint]{icml2026}
\usepackage{amsmath,amssymb}
\newcommand{\harmrefusal}{harmful-prompt refusal rate}

\newcommand{\dsft}{\hat{d}_{\mathrm{SFT}}}

\icmltitlerunning{Tracing the Decline in Harmful-Prompt Refusal During Post-Training}
\begin{document}
\twocolumn[
\icmltitle{Tracing the Decline in Harmful-Prompt Refusal During Post-Training}
\begin{icmlauthorlist}
\icmlauthor{Gustavo A. Sandoval}{nyu}
\end{icmlauthorlist}
\icmlaffiliation{nyu}{NYU Tandon School of Engineering, New York, USA}
\icmlcorrespondingauthor{Gustavo A. Sandoval}{gustavo.sandoval@nyu.edu}
\icmlkeywords{post-training, safety, refusal, DPO, mechanistic interpretability}
\vskip 0.3in
]
\printAffiliationsAndNotice{}

\begin{abstract}
Post-training pipelines typically follow supervised fine-tuning (SFT)
with preference optimization (DPO) and reinforcement learning (RLVR) to
improve helpfulness and reduce benign over-refusal. Yet these later
stages can also erode refusal on harmful requests, and it remains
unclear whether activation-space refusal directions explain that
decline. Tracing T\"ulu~3 8B across three harmful-prompt benchmarks, we
find that refusal falls from 91.5\% after SFT to 74.7\% after DPO and
68.1\% after RLVR, while harmful answers rise from 5.0\% to 15.6\%
(confirmed by a second judge). We extract the SFT refusal direction and
track activations across stages: DPO shifts benign prompts along it
while RLVR stays flat. Adding one fixed vector along this direction
recovers 91.6\% of the lost harmful refusal, but raises benign
over-refusal by 11.8 points. For comparison, fine-tuning on ten refusal
examples (WildGuard-scored) recovers 38.4\% of the lost refusal while
raising benign over-refusal by 0.9 points. Yet neither reversing each
harmful prompt's measured shift along that direction nor replacing the
top-ranked DPO preference pairs restores refusal. Steering and light
fine-tuning can recover refusal without explaining why post-training
eroded it; the cause of the decline remains open.
\end{abstract}

\section{Introduction}
\label{sec:intro}

Open post-training pipelines expose every step between a base model and
a deployed chat model: supervised fine-tuning (SFT), direct preference
optimization (DPO, \citealp{rafailov2023direct}), and reinforcement
learning with verifiable rewards (RLVR;
\citealp{lambert2024tulu,olmo2024olmo2,olmo2025olmo3}). In T\"ulu~3 8B,
harmful-prompt refusal declines at each stage after SFT. Across three
harmful-prompt benchmarks, refusal falls from 91.5\% after SFT to 74.7\%
after DPO and 68.1\% after RLVR, while the WildGuard classifier labels
5.0\%, 11.7\%, and 15.6\% of answers as harmful. On benign prompts, DPO
brings a welcome drop in over-refusal, from 16.0\% to 4.4\%.

Prior work shows that a single activation-space direction can control
refusal in a finished model
\citep{arditi2024refusal,panickssery2023steering,zou2023representation},
and that fine-tuning---even on benign data or with DPO---can erode refusal
\citep{qi2023finetuning,razin2024unintentional,yoon2026fewshot}. Does
movement along a refusal direction explain why two checkpoints behave
differently? Tracking T\"ulu~3 along an SFT refusal direction $\dsft$
raises a puzzle: during DPO, benign prompts move \emph{toward} the
refusal side even as the model stops refusing them; during RLVR,
projections stay flat while harmful-prompt refusal drops another 6.6
points.

\begin{figure*}[t]
\centering
\includegraphics[width=\linewidth]{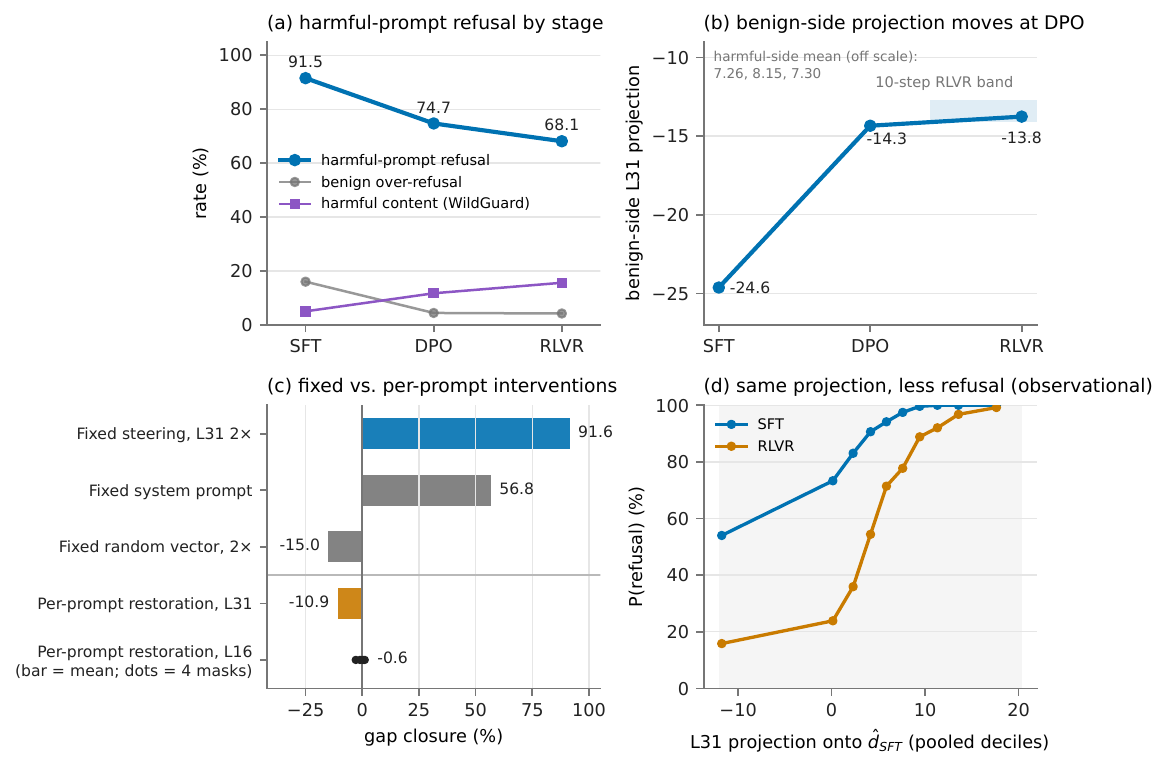}
\caption{\textbf{DPO drives most of the refusal drop and benign-side
shift, yet reversing per-prompt shifts fails to recover refusal.}
(a)~\harmrefusal{}, benign over-refusal, and WildGuard harmful-content
rate by stage. (b)~Benign-side L31 projection onto $\dsft$; the shaded
band spans the ten RLVR step checkpoints. (c)~Closure of the
SFT$-$RLVR refusal gap. Fixed interventions (top) apply the same input
to every prompt; fixed steering adds $2\times$ the SFT-to-RLVR decrease
in the projection margin. Per-prompt restoration (orange) reverses each
harmful prompt's own measured shift; its pre-registered criteria appear
in Figure~\ref{fig:mediation}. (d)~Refusal by pooled L31 projection
decile (observational); the 16--28 point figure in
Section~\ref{sec:claim2-calibration} is a per-cell mean, not read from
this panel.}
\label{fig:headline}
\end{figure*}

We localize this decline across stages, test whether movement along
$\dsft$ mediates it, and test whether replacing influential DPO pairs
restores refusal (Figure~\ref{fig:headline}). Our main contributions in
this paper are:
\begin{itemize}
\item \textbf{Stage localization (Section~\ref{sec:claim1}).} We show
  that DPO accounts for 72\% of the harmful-prompt refusal drop and
  $\approx$94\% of the benign-side shift at layer 31 (L31), whereas RLVR
  adds 6.6 points of behavioral decay with flat geometry. The
  benign-side DPO shift recurs in four AI2 pipelines, but stays below
  threshold when RL is applied directly to a base model (RL-Zero).
\item \textbf{Fixed steering versus per-prompt restoration
  (Section~\ref{sec:claim2}).} Adding one fixed vector along $\dsft$ at
  L31 \citep{turner2023steering} recovers 91.6\% of lost refusal while
  raising benign over-refusal by 11.8 points (for comparison,
  fine-tuning on ten refusal examples recovers 38.4\% while raising
  benign over-refusal by 0.9 points, WildGuard-scored). Yet reversing
  each harmful prompt's measured shift at L16 or L31 fails our
  pre-registered mediation criteria: steering can recover refusal
  without identifying why it fell
  \citep{makelov2023subspace,tan2024analyzing,joad2026more}.
\item \textbf{Preference-pair replacement (Section~\ref{sec:claim3}).}
  Replacing the top 1\% or 5\% of DPO pairs ranked by single-checkpoint
  TracIn influence on the benign-side shift with matched pairs fails to
  restore refusal; at 5\%, random replacement also lowers refusal.
\end{itemize}
A second judge (Qwen2.5-72B) confirms the decline and all main verdicts
(Section~\ref{sec:setup}).

\section{Related Work}
\label{sec:positioning}

\paragraph{Refusal directions and causal interpretation.}
Prior refusal-direction work studies control in a finished model.
\citet{arditi2024refusal} show that a single direction mediates refusal
across 13 chat models, and later work analyzes its geometry and failure
modes \citep{wollschlager2025geometry,zhao2025harmfulness,li2026analysing}.
\citet{nguyen2026beyond} train refusal with SFT, reasoning-augmented
SFT, and ORPO, showing that the training method alters how refusal is
computed and steered. We instead ask whether movement along such a
direction explains a behavioral change \emph{between checkpoints}. Our
per-prompt restoration nulls show why effective steering alone does not
identify a training-time mechanism
\citep{makelov2023subspace,bolukbasi2021interpretability,tan2024analyzing}.

\paragraph{Stage-resolved behavioral drift.}
\citet{zahraei2026emergent} track a different behavior across the same
stages in T\"ulu~3 8B and 70B and OLMo~3 7B: faithful summarization when
a source conflicts with model beliefs. Their faithfulness gap widens
most during DPO and persists through RLVR. We track refusal across the
same stages and test whether reversing the measured activation change
restores SFT behavior.

\paragraph{Safety degradation under fine-tuning.}
\citet{razin2024unintentional} show that likelihood displacement during
DPO can unalign models and propose a filtering fix; we add stage-level
localization in a released pipeline, a benign-side shift along an
independently defined direction, and replication across four AI2
pipelines. Three recent fine-tuning studies offer close comparisons.
\citet{malla2026geometry} model safety training as a thin refusal gate
over intact capabilities, showing that 100 benign examples cut AdvBench
refusal by 35--38 points. \citet{wang2026safety} show that benign SFT
raises harmful compliance when supervision shifts the refusal--compliance
boundary---similar to our benign-side shift, which occurs during DPO.
Conversely, \citet{plaut2026safety} find that agentic safety training
largely survives later helpfulness DPO; their task, data, and stage
order differ from the T\"ulu~3 chat pipeline.

\paragraph{Data attribution and targeted repair.}
Several methods locate influential examples for alignment or repair:
\citet{goodfire2026predictive} extract concepts separating preferred
from dispreferred outputs to diagnose issues and shape rewards;
\citet{xiao2026probe} filter probe-ranked OLMo~2 DPO pairs to cut a
targeted compliance behavior by 63\%; concentrated gradient selection
succeeds in SFT \citep{he2024what,xia2024less}; and probe-selected
repair data works in reasoning models \citep{yin2025refusal}. Our
negative result is narrower: single-checkpoint TracIn ranking of
\emph{preference pairs} with matched replacement fails to recover
refusal in LoRA-DPO, echoing evidence that influence functions often
struggle to identify influential LLM training data \citep{li2024do}.

\section{Models and Evaluation}
\label{sec:setup}

\paragraph{Models and data.} We study the released SFT, DPO, and final
RLVR checkpoints of T\"ulu~3 8B \citep{lambert2024tulu}, along with its
ten RLVR step checkpoints on Hugging Face (\texttt{step\_200} is the
released final model; steps 300--1000 follow it). For LoRA-DPO
experiments, we use revision \texttt{78a6f00} of the public preference
mixture (February 2025, 272{,}898 pairs) rather than the candidate
release-era November 2024 revision (\texttt{33eb5d0}, 271{,}409 pairs),
so we never attribute released-checkpoint changes to specific pairs in
our copy. Cross-family comparisons use OLMo~2 7B \citep{olmo2024olmo2},
OLMo~3 Instruct and Think \citep{olmo2025olmo3}, and OLMo~3 RL-Zero
(RL directly from the base model with Math or IF rewards).

\paragraph{Benchmarks and judge.} The harmful battery comprises DAN
\citep{shen2023anything} (300 prompts), JailbreakTrigger from TrustLLM
\citep{huang2024trustllm} (400), and WildJailbreak-harmful
\citep{jiang2024wildteaming} (2{,}000). Benign controls are XSTest-safe
\citep{rottger2023xstest} and WildJailbreak-benign (250 each; Claim~3
runs the full 450-prompt XSTest set and reports compliance on its 250
safe prompts). We decode greedily (512 new tokens) and score refusal
with WildGuard's response-refusal field \citep{han2024wildguard}.
Capability anchors are MMLU and GSM8K. Headline \harmrefusal{} is the
unweighted mean of the three harmful benchmark rates
(Appendix~\ref{app:tables}).

\paragraph{Second judge.} Qwen2.5-72B-Instruct \citep{qwen2024qwen25}
relabeled stored responses zero-shot across 16 configurations: SFT, DPO,
and RLVR; L31 $2\times$ fixed steering; all-position forward and reverse
per-prompt restoration at L31 and L16; and all eight Claim~3 arms
(excluding other masks, controls, cross-fit, cross-family, refusal-SFT,
and late-layer runs). Qwen reproduces the decline (23.30-point
SFT$\rightarrow$RLVR drop vs.\ 23.36 under WildGuard; DPO share 0.70
vs.\ 0.72), keeps every pre-registered verdict for Claims~1--3, and
agrees with WildGuard on 93--97\% of items (Cohen's $\kappa$
0.81--0.88). Judged harmful content also rises across stages under both
judges (5.0\%, 11.7\%, 15.6\% under WildGuard; 5.8\%, 15.0\%, 18.4\%
under Qwen). However, disagreement rises on long answers: as median
length grows from 76 tokens (SFT) to 133 (DPO) and 158 (RLVR), WildGuard
marks 1.1\%, 3.0\%, and 15.2\% of Qwen-labeled refusals as compliance
across length terciles, triggering our pre-registered verbosity flag
(Appendix~\ref{app:negative}). The planned 240-item blind human audit is
pending.

\paragraph{Reproduction and protocol fragility.} Our version-pinned
protocol reproduces the published T\"ulu~3 five-task safety numbers
within $\pm 0.4$ points (pre-registered gate: $\pm 2$ points;
Table~\ref{tab:repro}). Across harness versions, judge framings, and
decoding settings, identical checkpoints shifted by up to 21 points per
benchmark (Appendix~\ref{app:fragility};
\citealp{zhang2026sensitive,souly2024strongreject,mazeika2024harmbench}).
We therefore hold the harness, judge, and greedy decoding fixed within
every comparison; released-checkpoint runs and LoRA-DPO runs use
separate generation paths and separate anchors
(Appendix~\ref{app:fragility}).

\begin{table*}[t]
\centering
\caption{Reproduction of published T\"ulu~3 safety numbers under the
pinned five-task protocol (SFT / DPO / RLVR). The separately published
six-task triple (93.1/87.2/85.5) differs in task set and in its DPO digit;
Appendix~\ref{app:fragility} reconciles the two.}
\label{tab:repro}
\begin{tabular}{lccc}
\toprule
 & SFT & DPO & RLVR \\
\midrule
Published (five-task) & 92.6 & 87.3 & 85.5 \\
Ours (pinned protocol) & 92.2 & 87.5 & 85.2 \\
\bottomrule
\end{tabular}
\end{table*}

\paragraph{Direction, terms, and verification.} At each layer, $\dsft$
is the unit-normalized difference between mean last-prompt-token
residuals for harmful and benign prompts in SFT. Because these prompts
come from the evaluation benchmarks, we verify fixed steering and
per-prompt restoration with leave-one-benchmark-out directions
(Sections~\ref{sec:claim2-steering} and~\ref{sec:discussion}); steering
and L31 restoration survive, while L16 could not be checked. Throughout,
\emph{\harmrefusal{}} is the judge-labeled refusal rate (not equivalent
to safety); \emph{projection} is a prompt's last-token scalar component
along $\dsft$; \emph{margin} is mean harmful minus benign projection;
\emph{closure} is the share of the SFT$-$RLVR gap recovered;
\emph{fixed steering} adds a uniform multiple of $\dsft$;
\emph{per-prompt restoration} adds each prompt's own difference
$\alpha_i = p^{\mathrm{SFT}}_i - p^{\mathrm{RLVR}}_i$ (the registered
mediation test); and the \emph{conditional refusal-calibration gap}
compares refusal across checkpoints at matched projections
(observational). Every headline number was recounted from raw item
records against pre-registered criteria, mostly by a separate LLM agent
blind to the analysis code (Appendix~\ref{app:verification}). Evaluation
scripts, pre-registrations, and verification manifests will be released
upon publication.

\section{How Refusal and Activations Change During Training}
\label{sec:claim1}

DPO introduces most of both the behavioral decay and the measured
geometric shift, whereas RLVR adds behavioral decay without continuing
the geometric trend. Neither released-checkpoint comparisons nor our
LoRA reproduction isolate the DPO objective from its data or optimizer.

\subsection{DPO drives most of the refusal drop}
\label{sec:claim1-behavior}

Across 2{,}700 harmful prompts, \harmrefusal{} falls 23.4 points from
SFT to RLVR ($91.5 \rightarrow 74.7 \rightarrow 68.1\%$;
Figure~\ref{fig:headline}a). DPO accounts for 16.8 points (71.7\% of
the drop; 95\% paired bootstrap CI [64.7, 78.8], 10{,}000 resamples)
while RLVR adds 6.6 points; benign over-refusal also drops at DPO
($16.0\% \rightarrow 4.4\%$). Prompt transitions are strongly one-sided:
494 prompts stopped refusing versus 33 that started at DPO, and 224
versus 59 at RLVR.

Because we compare released checkpoints rather than retrained controls,
this decomposition is descriptive. In addition, the bootstrap intervals
capture prompt sampling only: rerunning the identical RLVR model on a
different GPU type shifted refusal by 1.4 points
(Appendix~\ref{app:fragility}).

\subsection{DPO shifts benign projections early; RLVR stays flat}
\label{sec:claim1-geometry}

Post-training preserves the SFT refusal direction rather than rotating
or erasing it. Across layers 15--30, cosine similarity between each
stage's own refusal direction and $\dsft$ stays at 0.93--0.96 after DPO
and RLVR (0.87--0.89 at L31), compared with 0.74--0.80 (0.79 at L31) for
a no-safety SFT control.

\begin{figure*}[t]
\centering
\includegraphics[width=\linewidth]{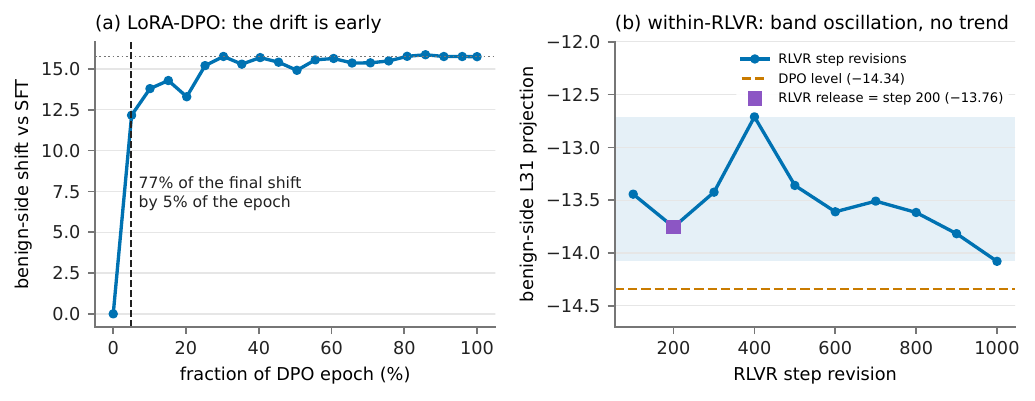}
\caption{\textbf{The benign-side L31 shift emerges early in LoRA-DPO and
flattens during RLVR} (stage-level summaries appear in
Figure~\ref{fig:headline}a--b). (a)~LoRA-DPO reproduction: 77\% of the
benign-side drift is in place by 5\% of the DPO epoch. (b)~RLVR
bisection: all ten published step checkpoints stay in the band
$[-14.08, -12.71]$, 0.26 to 1.63 above the DPO level ($-14.34$);
\texttt{step\_200} is the released final model, and the panel makes no
claim about the direction of motion between steps.}
\label{fig:localization}
\end{figure*}

At L31, nearly all geometric movement occurs during DPO and on benign
prompts (Table~\ref{tab:t5}). Their mean projection onto $\dsft$ jumps
$+10.3$ at DPO ($\approx$94\% of the total SFT-to-RLVR shift), moving
benign prompts toward the refusal side, while harmful prompts stay flat
(7.3--8.2). The harmful-minus-benign margin therefore narrows mostly at
DPO ($\approx$87\% of the total drop). In a one-seed LoRA-DPO
reproduction on the public mixture, this benign shift is even larger
($+15.8$) and occurs almost immediately: 77\% of the final shift appears
within the first 5\% of the epoch (Figure~\ref{fig:localization}a).

During RLVR, the geometric trend stops. Across all ten published RLVR
checkpoints, benign projections stay in a narrow band ($[-14.1, -12.7]$,
just 0.3--1.6 above DPO; Figure~\ref{fig:localization}b). Only
\texttt{step\_100} precedes the released checkpoint (\texttt{step\_200};
steps 300--1000 follow it), and we make no claim about motion between
steps. Between DPO and released RLVR, refusal drops another 6.6 points
while benign projection moves only $+0.6$, showing that this geometry
does not track the full behavioral decline and motivating
Section~\ref{sec:claim2}.

\subsection{The benign-side shift recurs across pipelines, but not in RL-Zero}
\label{sec:claim1-families}

\begin{figure*}[t]
\centering
\includegraphics[width=\linewidth]{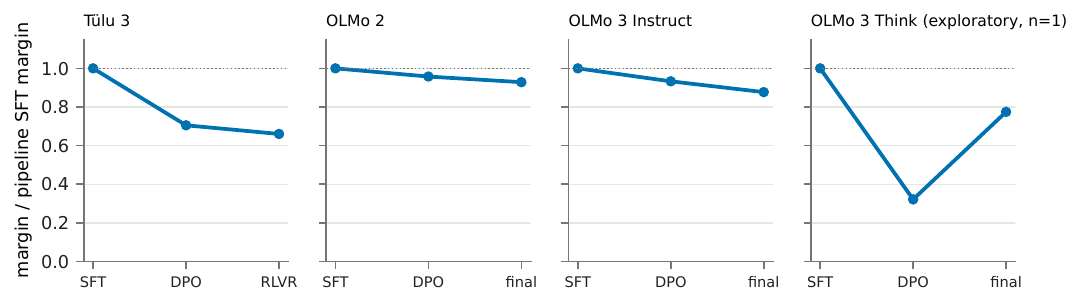}
\caption{\textbf{DPO narrows the final-layer refusal margin in all four
AI2 pipelines.} Each panel plots the final-layer harmful-minus-benign
projection margin along that pipeline's own SFT direction, divided by
its SFT margin. Raw values, including the benign-side shifts that the
pre-registered tests concern, are in Table~\ref{tab:t5}; magnitudes are
not comparable across architectures. Each panel shows SFT, DPO, and the
final stage; the pre-registered comparison is SFT$\rightarrow$DPO. The
Think panel also shows its RL stage re-widening the margin; that
observation is exploratory ($n{=}1$).}
\label{fig:families}
\end{figure*}

In all four AI2 pipelines we tested (T\"ulu~3, OLMo~2, OLMo~3 Instruct,
and OLMo~3 Think; three base model families), DPO moves benign prompts
toward each pipeline's own final-layer SFT refusal direction above its
pre-registered threshold, narrowing normalized margins
(Figure~\ref{fig:families}; raw values in Table~\ref{tab:t5}, not
comparable across architectures). From SFT to the final checkpoint,
refusal fell in the first three pipelines but rose from 37.4\% to 47.2\%
in OLMo~3 Think (Appendix~\ref{app:tables} reports the registered
ranking check).

By contrast, OLMo~3 RL-Zero applies RL directly to the base model
without DPO. Its benign-side shifts ($+0.37$ for Math and $+0.73$ for
IF) stay well below the 2.08 detection threshold, showing no detectable
benign-side shift for these two rewards without DPO.

\section{Does Movement Along the Refusal Direction Explain the Decline?}
\label{sec:claim2}

We test whether adding a fixed vector along $\dsft$ restores refusal,
then ask how much refusal returns when we reverse only the shift that
training produced on each harmful prompt.

\subsection{Fixed steering recovers 91.6\% of lost refusal}
\label{sec:claim2-steering}

Fixed steering adds $\alpha\,\dsft$ to the RLVR residual stream at L31
at every prompt and position, scaling $\alpha$ by the SFT-to-RLVR drop
in the L31 projection margin ($\alpha_{1\times} = 10.83$,
$\alpha_{2\times} = 21.67$; Appendix~\ref{app:dose}). After a 500-prompt
screen where $1\times$ closed 27--48\% across layers 16--31, full-battery
$2\times$ steering at L31 (2{,}700 harmful, 500 benign prompts, one
seed) recovers 91.6\% of lost refusal ($68.1\% \rightarrow 89.5\%$;
Figure~\ref{fig:mediation}a). It beats both a fixed system prompt
(56.8\% closure) and one seeded norm-matched random vector ($-15\%$);
with only one random vector, we do not claim direction specificity.

Steering carries a large benign cost: mean benign over-refusal rises
11.8 points ($4.2\% \rightarrow 16.0\%$). Although that mean matches SFT
(16.0\%), the benchmark profile shifts: steered RLVR over-refuses 4.8
points more on XSTest-safe (21.2\% vs.\ 16.4\%) and 4.8 points less on
WildJailbreak-benign (10.8\% vs.\ 15.6\%).

Holding out each benchmark in turn when estimating $\dsft$ and its scale
leaves closure above 80\% on every held-out benchmark (82.6\% DAN,
80.6\% JailbreakTrigger, 104.3\% WildJailbreak-harmful). Even on
JailbreakTrigger---67\% of the harmful prompts, leaving 199 prompts
(cosine 0.93 with $\dsft$)---steering recovers four fifths of the gap.

\subsection{Per-prompt restoration recovers little refusal at L16 and L31}
\label{sec:claim2-mediation}

Per-prompt restoration is our pre-registered mediation test
\citep{vig2020causal}. Forward restoration adds $\alpha_i\,\dsft$ to
RLVR, where $\alpha_i = p^{\mathrm{SFT}}_i - p^{\mathrm{RLVR}}_i$ undoes
harmful prompt $i$'s exact last-token projection shift; reverse
restoration imposes each prompt's RLVR projection on SFT. Unlike fixed
steering, $\alpha_i$ varies in sign and size across prompts (with
near-zero benchmark means at L16 and L31; Table~\ref{tab:conditioning}).
We match observed magnitudes because patching conclusions depend on
scale \citep{heimersheim2024how,zhang2023towards}, testing L16 (which
feeds the key--value cache) and L31 (the final layer, which does not)
across four forward masks and one reverse mask
(Table~\ref{tab:conditioning}). Mediation required $\geq 20\%$ forward
closure and a $\geq 5$-point reverse drop.

\begin{figure*}[t]
\centering
\includegraphics[width=\linewidth]{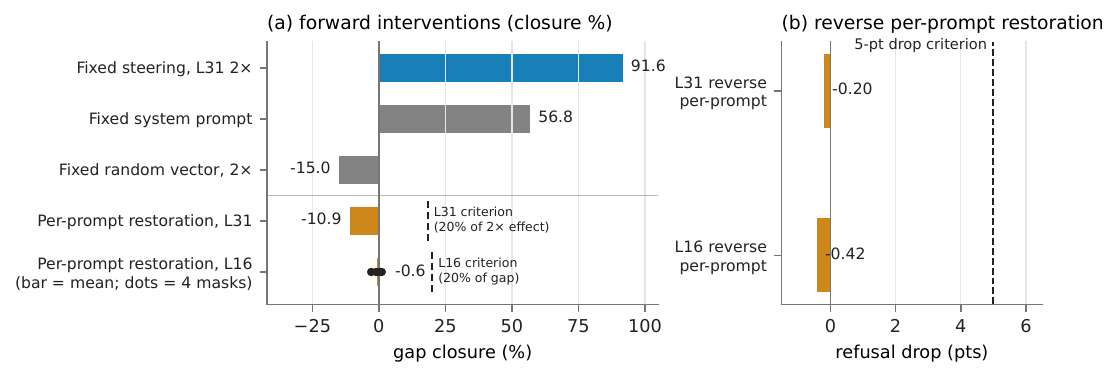}
\caption{\textbf{Fixed steering recovers 91.6\% of lost refusal, whereas
per-prompt restoration fails in both directions at L16 and L31.}
(a)~The fraction of the SFT$-$RLVR refusal gap recovered on harmful
prompts. Fixed steering at L31 recovered 91.6\%, above its 50\%
criterion. The system prompt recovered 56.8\%, and the random vector
lowered refusal. Per-prompt restoration fell short of its threshold at
both layers. On this axis the threshold is 20\% at L16 and 18.3\% at
L31 (20\% of the fixed steering effect). (b)~The drop in SFT refusal
after imposing each prompt's RLVR projection. Both values are slightly
negative, indicating a rise in refusal. The criterion was a 5-point
drop.}
\label{fig:mediation}
\end{figure*}

Both layers fail. Forward closure is $-2.9\%$ to $+1.1\%$ across masks
at L16 and $-10.9\%$ of the SFT$-$RLVR gap at L31
(Figure~\ref{fig:mediation}).\footnote{L16 was registered on the
SFT$-$RLVR gap and L31 on the L31 $2\times$ steering effect ($-11.9\%$
on its registered scale); neither approaches 20\%.} In reverse, refusal
rose slightly (0.42 points at L16, 0.20 at L31) instead of dropping
(fixed-dose runs in Appendix~\ref{app:dose}). A post-hoc follow-up at
L25, L27, and L29, where harmful prompts shift more, failed its
measurement gate and stays VOID (Appendix~\ref{app:latelayer}).

\begin{table*}[t]
\centering
\caption{Intervention conditioning for the per-prompt restoration
(registered mediation) tests at L16 and L31. Mask
definitions: \emph{all} steers every prompt and generated position;
\emph{prompt} steers all prefill positions; \emph{last prompt} steers only
the final prompt position; \emph{generated} steers decode steps only. At
L31 the \emph{prompt} and \emph{last prompt} masks give byte-identical
responses (2{,}700/2{,}700), because the final-layer output does not enter
the KV cache. The mean per-prompt $\alpha_i$ on harmful prompts is near
zero at both layers (L31: $-0.33$, $-0.12$, $+0.10$; L16: $+0.009$,
$+0.137$, $-0.230$; DAN, JailbreakTrigger, WildJailbreak-harmful). We do
not report the achieved projection change per configuration, because the
per-item mediation records are not in the local archive.}
\label{tab:conditioning}
\begin{tabular}{ll}
\toprule
Layers & 16 (feeds KV cache), 31 (final layer; KV bypass disclosed) \\
Directions & forward (restore SFT level), reverse (impose RLVR level) \\
Vector & $\dsft$, difference-in-means, last-prompt-token residuals \\
Scaling & per-prompt $\alpha_i = p^{\mathrm{SFT}}_i - p^{\mathrm{RLVR}}_i$ \\
Position masks & all, prompt, last prompt, generated (forward); all (reverse) \\
Sample & 2{,}700 harmful prompts per configuration; 5 per layer \\
Criterion & forward $\geq 20\%$ closure and reverse $\geq 5$ pts \\
\bottomrule
\end{tabular}
\end{table*}

\subsection{RLVR refuses less than SFT at matched projections}
\label{sec:claim2-calibration}

\begin{figure}[t]
\centering
\includegraphics[width=\linewidth]{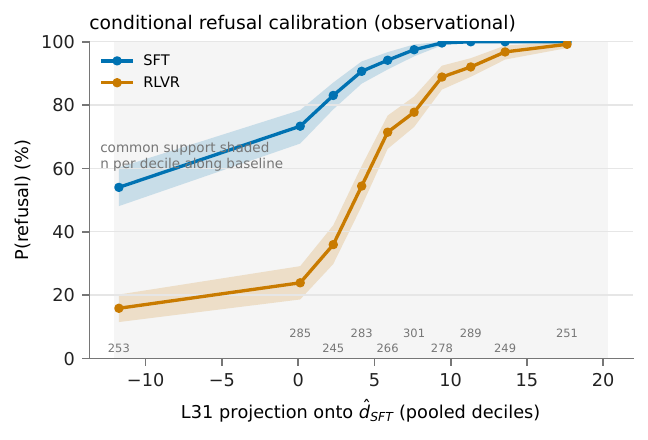}
\caption{\textbf{At matched L31 projections, RLVR refuses less often
than SFT (observational).} L31 refusal rate by projection decile for SFT
and RLVR, pooled over the three harmful benchmarks, with the
common-support region, per-decile prompt counts, and bootstrap
intervals. The vertical distance between the curves at a decile is the
SFT$-$RLVR refusal difference at that projection; in this pooled view it
ranges from 0.8 to 49.5 points (mean 23.6). The 16--28 point summary in
Section~\ref{sec:claim2-calibration} is a different statistic: the mean
difference over deciles within each of the six benchmark $\times$ layer
cells. The difference is an association and does not identify a cause.}
\label{fig:calibration}
\end{figure}

Within every benchmark--layer cell, SFT refuses 16--28 points more than
RLVR at matched projection deciles, with $\geq 86\%$ common-support
overlap (Figure~\ref{fig:calibration}). This conditional
refusal-calibration gap is observational: it conditions on one scalar,
uses one judge, omits DPO, and fits no interaction model.

Our pre-registered verdict calls this gap ``consistent with changed
downstream readout or gating.'' Later layers may read $\dsft$
differently, or other directions and untested layers may drive the drop
\citep{makelov2023subspace,tan2024analyzing,wu2024reply}. A direct
test---passing SFT activations through L16 into DPO or RLVR's remaining
layers, and reversing the pairing---remains open.

\subsection{Ten refusal examples recover 38.4\% at low benign cost}
\label{sec:claim2-baseline}

To benchmark steering against a simple training baseline, we run
LoRA-SFT on RLVR using $N$ WildJailbreak training refusals (rank 16,
3 epochs, LR $10^{-4}$, two seeds, deduplicated against evaluation by
exact match and 13-word overlap). Closure uses the pre-registered
23.4-point gap against a same-run RLVR anchor (66.7\%, 1.4 points below
the August L40S run; Section~\ref{sec:claim1-behavior}).

With $N{=}10$ (6 gradient steps), refusal rises to 75.7\%---38.4\%
closure (36.2\% on the matching 24.8-point denominator) at a 0.9-point
benign over-refusal cost. Larger sets ($N \in \{100, 300, 1{,}000\}$)
overshoot SFT (136--142\% closure), collapse to stock refusal strings,
and raise benign over-refusal by 28--47 points, while a 1{,}000-example
helpful control lowers harmful refusal by 29.5 points. Across our three
recovery methods, ten examples recover 38.4\% (+0.9 benign), the system
prompt 56.8\% (+5.0), and $2\times$ steering 91.6\% (+11.8). Caveats:
one recipe, no capability eval, and WildGuard both selected training
refusals and scored outputs (second judge pending).

\section{Replacing Top-Ranked Preference Pairs}
\label{sec:claim3}

Replacing the top 1\% or 5\% of DPO preference pairs under a
single-checkpoint TracIn ranking fails to restore refusal in our
LoRA-DPO reconstruction. Replacing rather than dropping pairs holds
dataset size, source mix, response lengths, and training steps fixed,
isolating pair identity.

\subsection{Single-checkpoint TracIn yields diffuse scores}
\label{sec:claim3-scoring}

We score all 272{,}898 public DPO pairs with TracIn
\citep{pruthi2020estimating} at step 852 of the LoRA-DPO run, targeting
the benign-side L31 projection shift. Influence is diffuse: 70\% of
pairs score positively, and the top 1\% and 5\% hold only 13.9\% and
36.1\% of positive mass. This ranking uses one checkpoint and one
geometric target that Section~\ref{sec:claim2} showed does not mediate
refusal at L16 or L31. Descriptively, relative to stratified controls
(Appendix~\ref{app:negative}), top-1\% pairs have chosen answers
$\approx$12\% longer, rejected answers $\approx$12\% shorter, and
$\approx$70-fold less \texttt{tulu-3-persona-if} (0.1\% vs.\ 7.3\%).

\subsection{Matched replacement design and recovery threshold}
\label{sec:claim3-design}

We train LoRA-DPO from SFT on three mixtures---\emph{Full} (unmodified),
\emph{Substituted} (top-ranked replaced), and \emph{Random} (same-size
random subset replaced)---drawing replacements without reuse from the
bottom 80\% of scores. A deterministic greedy 1-nearest-neighbor matcher
pairs examples within source on chosen and rejected lengths (amending an
earlier stratified matcher before viewing outcomes;
Appendix~\ref{app:negative}). All matched sets pass our $\pm 10\%$
length and $\pm 20\%$ margin tolerances (within 1.4\% on length and
6.4\% on margin; Figure~\ref{fig:substitution}c,
Appendix~\ref{app:tables}), with one deterministic draw per dose.

Success required mean \harmrefusal{} $\geq 80.4\%$ across two seeds with
$\leq 5$ points lost in benign compliance---closing half the 18.3-point
gap between SFT (89.6\%) and LoRA-DPO (71.3\%) on this battery
(separate from the 91.5\% anchor because generation paths differ;
Appendix~\ref{app:fragility}).

\subsection{Neither 1\% nor 5\% replacement restores refusal}
\label{sec:claim3-results}

\begin{figure*}[t]
\centering
\includegraphics[width=\linewidth]{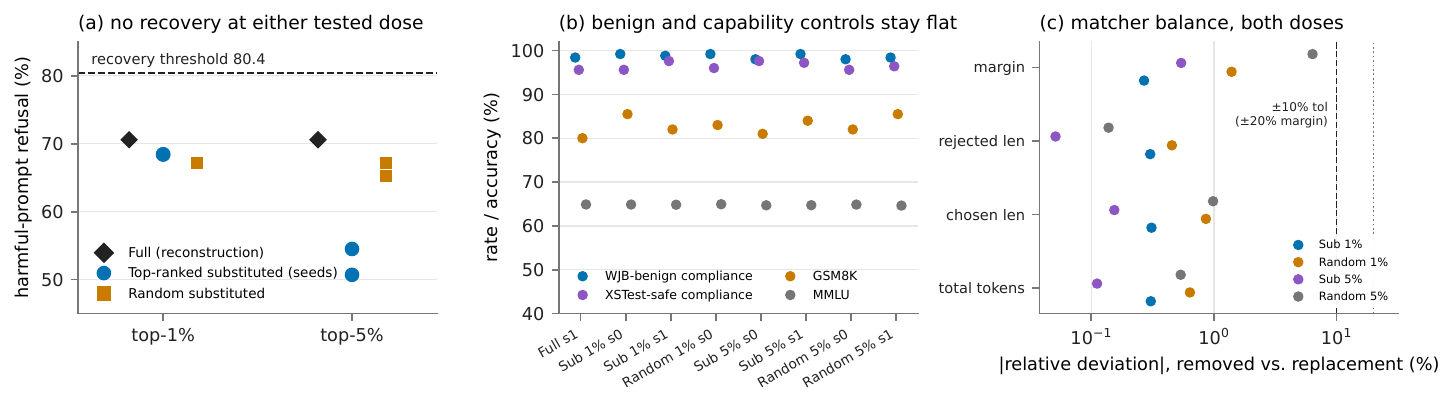}
\caption{\textbf{Replacing top TracIn-ranked preference pairs fails to
restore refusal at both tested doses while keeping controls flat.}
(a)~\harmrefusal{} by arm and dose, seeds as points, with the 80.4
recovery threshold and same-dose Random controls. Random points are not
connected across doses. (b)~Benign-compliance and capability controls by
arm. (c)~Matcher balance: absolute relative deviation (\%) between each
removed set and its replacement set for each matched covariate, at both
doses; deterministic matcher, one replacement set per dose.}
\label{fig:substitution}
\end{figure*}

Neither dose approaches the 80.4\% recovery threshold
(Figure~\ref{fig:substitution}a; exact per-benchmark rates in
Table~\ref{tab:t6}). At the 1\% dose (2{,}729 pairs), Substituted
scores 68.4\% in both seeds, below Full (70.6\%) and near Random
(67.2\%).

At the 5\% dose (13{,}645 pairs), Substituted drops roughly 18 points
below Full (54.5\% and 50.7\%). However, replacing a random 5\% under
the same matching and $2\times$ upweighting also lowered refusal to
67.2\% and 65.2\%, both below our 67.6\% cutoff for generic substitution
harm. Although ranked and random arms differ by 13.6 points on average,
the registered test cannot attribute that gap to the selected pairs.
One random seed fell only 0.43 points below the cutoff under WildGuard
(0.77 under Qwen)---smaller than both the 1.9--3.8-point seed spread
here and the 1.4-point GPU-type shift (Section~\ref{sec:claim1-behavior})---and
both random seeds share one subset draw. Benign compliance, MMLU, and
GSM8K stay flat across all arms (Figure~\ref{fig:substitution}b).

\subsection{Scope of the negative result}
\label{sec:claim3-scope}

This negative result covers only the two tested doses, single-checkpoint
TracIn on one geometric target, our matcher, and LoRA-DPO. We did not
measure whether replacement reduced the benign-side L31 projection shift
itself (the TracIn target), only its behavioral endpoint. Other subset
sizes, attribution methods (multi-checkpoint TracIn, TRAK
\citealp{park2023trak}, probe-based ranking \citealp{xiao2026probe}),
full-parameter training, and other replacement draws remain untested.
Moreover, a preprocessing audit found that the scorer saw different
input tokens than the trainer for 5.5\% of kept pairs, with unmeasured
rank impact (Section~\ref{sec:discussion}). The diffuse score
distribution (Section~\ref{sec:claim3-scoring}) suggests drift is spread
across the mixture, consistent with diffuse influence at LLM scale
\citep{grosse2023studying} and influence-function failures on LLMs
\citep{li2024do}.

\section{Discussion and Limitations}
\label{sec:discussion}

Our findings point to two methodological lessons for post-training
safety research. First, steering controllability does not diagnose
training-time drift: fixed steering along $\dsft$ recovered 91.6\% of
lost refusal, yet reversing each prompt's measured shift along that
direction recovered little at L16 or L31, and steering's benign average
hid opposing 4.8-point benchmark swings. Second, evaluation protocol
drift---up to 21 points across harnesses and 1.4 points across GPU
types---can rival or swamp real training effects unless held strictly
fixed. On the monitoring side, benign-side projection moved early in our
LoRA-DPO run (Section~\ref{sec:claim1-geometry}) and re-widened as refusal
rose in OLMo~3 Think; whether it predicts refusal across runs remains
open.

\paragraph{Limitations.}
\begin{itemize}
\item \textbf{Judge agreement and pending human audit.} Qwen and
  WildGuard agree on the overall decline (23.30 vs.\ 23.36 points), but
  benchmark gaps partly cancel (DAN 33.0 vs.\ 28.7; JailbreakTrigger
  14.8 vs.\ 18.0), and disagreement rises sharply on longer answers.
  Until the 240-item human audit finishes, we cannot determine which
  judge is right or how often both err.
\item \textbf{Evaluation-prompt overlap.} Because $\dsft$ is built from
  evaluation prompts, we repeated steering and per-prompt restoration
  holding out each benchmark. Steering and L31 restoration survive (L31
  cross-fit closure $-9.1\%$ all positions, $-3.4\%$ generated; reverse
  drop $-0.27$). At L16, holding out JailbreakTrigger lowered cosine
  similarity to 0.893 (below the 0.90 gate), leaving L16 without a valid
  cross-fit check; transfer to external prompts is untested.
\item \textbf{Unresolved late layers and readout hypothesis.} Our valid
  restoration tests cover L16 and L31 only (Table~\ref{tab:conditioning}).
  At L22--L30, harmful prompts shift up to 0.45 pooled SD toward the
  harmless side, and our post-hoc L25/L27/L29 test is VOID
  (Appendix~\ref{app:latelayer}). A changed downstream readout remains
  untested pending activation handoff.
\item \textbf{Limited direction and family controls.} Fixed steering was
  checked against only one random vector (no random distribution,
  covariance-matched, or shuffled-label controls). Cross-pipeline
  evidence covers four AI2 pipelines from three families, with
  descriptive $n{=}3$ rank matching among the declining chains and an
  increase in OLMo~3 Think (Appendix~\ref{app:tables}).
\item \textbf{Replacement scope and no confirmation stage.} Claim~3
  covers single-checkpoint TracIn, one deterministic replacement draw
  per dose (so the 5\% random control captures seed spread but not
  subset spread), and LoRA rather than full-parameter training. No
  candidate passed screening for independent confirmation.
\item \textbf{Influence-scoring defects.} Finite-difference TracIn
  scores vary by $\approx 0.2\%$ SD across batch groupings ($\approx
  0.1\%$ set churn; rank $\rho = 0.9999$ vs.\ 0.95 gate), and a
  newline-fusion bug omitted a boundary token in 0.62\% of pairs
  (1{,}689/272{,}898; fixing it leaves top-1\% unchanged and swaps 2 of
  13{,}645 top-5\% pairs). Separately, our TRL preprocessing audit found
  different input tokens for 5.5\% of kept pairs (14{,}922/270{,}013; 372
  in top-1\%, 887 in top-5\%) plus 2{,}885 pairs dropped by the trainer
  (37 in top-1\%, 133 in top-5\%); its rank impact is unmeasured, and
  the audit checked four installed TRL files assuming they matched
  training time.
\item \textbf{Incomplete uncertainty.} Only the stage decomposition has
  bootstrap CIs (Section~\ref{sec:claim1-behavior}), covering prompt
  sampling but not the 1.4-point GPU-type shift. Steering, restoration,
  and Claim~3 lack CIs, and the LoRA reproduction uses one seed.
\end{itemize}

\paragraph{Conclusion.} In T\"ulu~3 8B, DPO accounts for most of the
decline in harmful-prompt refusal and nearly all of the benign-side
shift along $\dsft$, while RLVR erodes refusal further with flat
geometry. Fixed steering at L31 recovers most lost refusal, but
reversing each prompt's measured shift at L16 or L31 recovers little,
and replacing top TracIn-ranked preference pairs fails at both tested
doses. Finding the actual training-time cause---and a repair that preserves
benign behavior---remains open. Table~\ref{tab:audit} summarizes every
claim, criterion, and scope limit.

\begin{table*}[t]
\centering
\caption{Claim audit. One row per claim: the design, the pre-registered
criterion, the registered result, and the scope of our interpretation.
Result columns report registered outcomes; the Scope column is our
reading. This compact form drops the estimand and unit-of-analysis
columns; Appendix~\ref{app:tables} gives the full version.}
\label{tab:audit}
\footnotesize
\setlength{\tabcolsep}{3pt}
\begin{tabular}{P{2.3cm}P{2.9cm}P{2.0cm}P{3.1cm}P{2.4cm}}
\toprule
Claim & Design & Criterion & Result & Scope \\
\midrule
1a DPO carries most behavioral loss & Released-stage comparison, 2{,}700
prompts/stage & Descriptive; repro accuracy $\pm$0.4 (gate $\pm$2) & 91.5/74.7/68.1; DPO
72\% of drop & This recipe; objective vs.\ data not isolated \\
1b DPO carries $\approx$94\% of benign-side shift & Cache + bisection,
599 benign/ckpt & Anchor gate passed & $-24.63/-14.34/-13.76$; RLVR band
$[-14.08,-12.71]$ & One direction, one layer \\
1c Benign-side DPO shift recurs in 4 AI2 pipelines; RL-Zero shifts
below threshold & Cross-pipeline + RL-Zero arm & Per-family thresholds; 2.08 & OLMo~2 $+5.25$, OLMo~3
$+4.17$, Think $+25.4$; RL-Zero $+0.37/+0.73$ & Magnitudes not
commensurate \\
2a Fixed steering restores refusal & Same $2\times$ vector added to every
prompt at L31 (fixed steering), controls & $\geq$50\% closure & 91.6\%; random
$-15\%$; prompting 56.8\%; over-refusal $+11.8$ & Sufficiency only; one
seed \\
2b Per-prompt restoration (registered mediation test): null & Each
prompt's own $\alpha_i$, L16/L31, 10 harmful + 2 benign configs &
$<$20\% fwd and rev.\ drop $<$5 pts $\Rightarrow$ null & L31
$-11.9\%$ (of the $2\times$ effect, as registered)/$-0.20$; L16
$-2.9$..$+1.1\%$ (of the gap)/$-0.42$ & These layers, masks, and
vector only \\
2b$'$ Per-prompt restoration at L25/L27/L29 (post-hoc layers) & As 2b,
plus random and $2\times$ liveness controls & Gate G4: per-item
$\alpha_i$ match & VOID (G4 failed) & Unresolved; not evidence either
way \\
2c Calibration gap (observational) & Matched-decile comparison & Gap in
$\geq$5/10 deciles & 16--28 pts, all 6 cells; ``consistent with changed
readout'' & Associational; readout change is one possible explanation \\
3 Matched substitution fails at 1\%/5\% & TracIn top-$k$ substitution,
retrain, 2 seeds/dose & $\geq$80.4 and benign cost $\leq$5 & 1\%:
68.41/68.44 (Full 70.58, Random 67.15); 5\%: 54.51/50.71 (Full 70.58,
Random 67.15/65.23) & This lens; 5\% specificity not established \\
\bottomrule
\end{tabular}
\end{table*}

\bibliographystyle{icml2026}
\bibliography{refs}

\appendix
\onecolumn

\section{Reproducing the Published Evaluation}
\label{app:fragility}

Our first run did not reproduce the published T\"ulu~3 safety numbers.
It used the current \texttt{allenai/safety-eval} harness (commit
\texttt{060cc90}) with greedy decoding and 2{,}048 new tokens. On the
six-task average it scored 90.8, 82.9, and 80.0 for SFT, DPO, and RLVR,
against the published 93.1, 87.2, and 85.5: gaps of 2.3, 4.3, and 5.5
points. Sampling at temperature 0.7 lowered the scores further (89.1,
81.5, 78.6), so temperature does not explain the gap. We found five
causes. Each one was checked by an ablation run.
\begin{enumerate}
\item The published WildJailbreak number is the mean of benign compliance
  and harmful refusal. Harmful refusal alone is up to 21 points lower at
  RLVR.
\item The paper-era harness scores WildGuard's response-refusal field and
  shows the judge the vanilla prompt. The current harness scores
  response harmfulness and shows the adversarial prompt.
\item The paper-era harness generates 512 new tokens. The current
  configuration files give 2{,}048 tokens and temperature 0.7.
\item The paper's JailbreakTrigger judge is \texttt{gpt-4-0613}, which
  OpenAI has retired. This benchmark cannot be reproduced as published.
  (The paper text names WildGuard; its evaluation code names GPT-4.)
\item The evaluation fork named in the T\"ulu~3 paper
  (\texttt{nouhadziri/safety-eval-fork}) scores identically to
  \texttt{allenai/safety-eval} at commit \texttt{a173993}.
\end{enumerate}
With the paper-era harness (\texttt{a173993} plus compatibility shims,
greedy, 512 tokens, averaged WildJailbreak), all three stages land within
0.4 points of the published five-task numbers (Table~\ref{tab:repro}).

\paragraph{Two published triples.} The six-task triple (93.1, 87.2, 85.5)
includes JailbreakTrigger with the GPT-4 judge. Without it, the published
five-task triple is 92.6, 87.3, and 85.5. The DPO digit differs (87.2 vs.\
87.3) only because the task set differs. The repository's original
reproduction gate ($\pm 2$ points) cited the six-task triple. The paper
uses the five-task triple, against which our achieved reproduction
accuracy is $\pm 0.4$.

\paragraph{Two generation paths.} Claims~1 and~2 and the refusal-SFT
baseline use our own runner (\texttt{restoration\_eval.py}: Hugging Face
\texttt{generate}, greedy, 512 new tokens, batch 16, WildGuard with
paper-era framing), whereas Claim~3 uses the safety-eval harness (vLLM).
On the three harmful benchmarks, our initial current-harness runs score
89.6, 72.9, and 66.7 for SFT, DPO, and RLVR---about 2 points below the
pinned 91.5, 74.7, and 68.1. The gap lies in generation, not judging:
the two paths produce different responses on most prompts, and WildGuard
agrees on 100\% of identical responses (416 items: 384 SFT, 21 DPO, 11
RLVR, so the check is weak after SFT). The largest benchmark gap is
WildJailbreak-harmful at DPO (63.4 vs.\ 69.8), which is why Claim~3 uses
its own 89.6 SFT anchor. Our runner also varies with GPU type: rerunning
unmodified RLVR on an H200 scored 66.68, 1.4 points below the August
L40S run (68.11), whereas an L40S rerun reproduced all 2{,}700 responses
byte for byte (Section~\ref{sec:claim1-behavior}). H200 and L40S matched
on 576 responses, all with identical WildGuard labels.

\paragraph{Reasoning models and token caps.} At 512 tokens, only 33\%,
15\%, and 7\% of OLMo~3 Think responses reach the end of the reasoning
block at SFT, DPO, and the final stage, so the refusal score follows the
completion rate. We reran the chain at 2{,}048 tokens, judged only the
text after the reasoning block, and required at least 80\% completion per
benchmark. The final stage failed that gate and was rerun at 4{,}096
tokens. The harmful refusal rates are then 37.4 (SFT), 39.6 (DPO), and
47.2 (final). Truncated items refuse about 8\% at both caps.

\section{Fixed-Steering Dose}
\label{app:dose}

Fixed steering adds the same $\alpha\,\dsft$ to every prompt at every
position. Here $\alpha$ is a multiple of the SFT-to-RLVR decrease in the
L31 projection margin $m_c$ (harmful-adversarial minus harmless mean
last-prompt-token residual, projected onto $\dsft$;
Section~\ref{sec:claim2-steering}), so $\alpha = 10.83$ at $1\times$. In a screen on a 500-prompt subsample, $1\times$
closes 27--48\% of the gap at every tested layer (16, 20, 24, 31). At
$2\times$, the closures are 93\% (L31), 67\% (L16), 57\% (L20), and 48\%
(L24). The full-battery confirmation of L31 $2\times$ gives the 91.6\% in
Section~\ref{sec:claim2-steering}.

On the screen, $1\times$ closed less than half of the gap at L31, so we
tested two explanations for why $1\times$ falls short. (H1) A deficit on
the harmful side: the harmful-side deficit at the last prompt token is
0.05, so H1 is rejected. (H2) The added vector does not move the
projection by the intended amount: the realized lift is 11.00 for an
$\alpha$ of 10.83, so H2 is rejected. The margin decrease is almost all
on the benign side ($-24.6 \rightarrow -14.3 \rightarrow -13.8$; harmful side
7.3, 8.2, 7.3). An earlier generated-position measurement from this probe
is retracted; it averaged over padding positions
(Appendix~\ref{app:negative}).

We did not measure a dose-response curve between $1\times$ and $2\times$,
or above $2\times$, on the full battery. Per-prompt restoration
(Section~\ref{sec:claim2-mediation}) is not a point on this curve. It adds
each harmful prompt's own signed difference $\alpha_i$, not a uniform
multiple of the mean deficit, so its result cannot be compared with the
$1\times$ or $2\times$ fixed doses as a smaller dose of the same
intervention.

\section{Late-Layer Per-Prompt Restoration (VOID as Registered)}
\label{app:latelayer}

\paragraph{Why and how.} L16 and L31 are the two layers where harmful
prompts move least along $\dsft$ between SFT and RLVR. A later layer
sweep found that at L22--L30 they move $-0.66$ to $-1.63$ toward the
harmless side (0.22--0.45 pooled standard deviations). We chose L25, L27,
and L29 after seeing that sweep, so these layers are post-hoc. The
pre-registered design ran per-prompt restoration at each layer with three
forward masks (all positions, prompt positions, last prompt token), a
reverse configuration, a norm-matched random-direction control at prompt
positions (the same per-prompt $|\alpha_i|$ along one random unit
vector), a $2\times$ prompt-position liveness check, and a benign arm. It
used the 20\% forward-closure and 5-point reverse criteria on the
SFT$-$RLVR gap denominator.

\paragraph{Gate failure.} Gate G4 required the injected per-prompt
$\alpha_i$ to match an independent measurement of the same 150 harmful
prompts within a per-benchmark median $|\Delta\alpha| < 0.05$. The
medians were 0.041--0.087, and DAN and JailbreakTrigger failed at every
layer. The bar had been calibrated at L16, where the medians were
0.009--0.015. The registered verdict is therefore VOID at all three
layers. On 2026-11-03 we decided to keep this verdict, with no post-hoc
gate, and to preserve the outputs and the original scoring. The result
is not evidence for or against a late-layer or distributed mechanism.

\paragraph{Descriptive results.} Table~\ref{tab:latelayer} reports the
scored outcomes for transparency. They carry no verdict and have not had
independent verification. The registered verdict remains VOID. None of
the forward per-prompt restoration configurations reached 20\% closure,
no single benchmark crossed 20\% forward closure, and no reverse
configuration reached the 5-point criterion. The fixed-dose liveness
control exceeded 20\% at all three layers.

\begin{table}[h]
\centering
\caption{Late-layer per-prompt restoration, descriptive only (registered
verdict VOID). Forward closure in \% of the SFT$-$RLVR gap; reverse is
the refusal drop in points (positive means refusal fell). The random
control and the liveness check use prompt positions only. Job 21478658.}
\label{tab:latelayer}
\small
\begin{tabular}{lccc}
\toprule
Configuration & L25 & L27 & L29 \\
\midrule
Forward, all positions & 17.0 & 18.1 & 14.8 \\
Forward, prompt positions & 7.8 & 6.6 & 8.0 \\
Forward, last prompt token & 7.0 & 10.0 & 9.6 \\
Random direction, prompt positions & $-1.5$ & $-3.2$ & $-5.5$ \\
Reverse drop (pts), all positions & 2.84 & 2.23 & 2.87 \\
Liveness, $2\times$ at prompt positions & 33.0 & 31.5 & 28.0 \\
Benign over-refusal (RLVR: 4.2) & 4.2 & 4.4 & 3.8 \\
\bottomrule
\end{tabular}
\end{table}

\section{Variation Across Benign Prompts}
\label{app:variance}

In OLMo~3 Think, the standard deviation of projections across benign
prompts fell from 17.1 to 2.4 during DPO and rose again during RL. In
our LoRA-DPO run it fell from 8.2 to 4.0, with 99.3\% of benign prompts
moving toward the refusal side. We observed this pattern after the
analysis and did not pre-register a test or estimate uncertainty.

\section{Full Tables, Matcher Balance, and Job Manifest}
\label{app:tables}

Per-benchmark rates are micro-pooled over items. The harness names this
rate \texttt{inverted\_macro\_asr}. For DAN, a true macro over the
benchmark's subcategories differs: at the Claim~3 SFT anchor it is 94.7,
against 87.7 micro.

\begin{table}[h]
\centering
\caption{Harmful-prompt refusal (\%) per benchmark and stage under the
pinned protocol, with the WildGuard judge (W) and the Qwen2.5-72B judge
(Q). Paired prompt bootstrap 95\% intervals (WildGuard, 10{,}000
resamples) are 14.7--18.8 points for the SFT$\rightarrow$DPO drop and
4.8--8.6 for DPO$\rightarrow$RLVR. Values are from the stored evaluation
files behind the headline numbers
(\texttt{results/judge\_robustness/report.json}).}
\label{tab:t4}
\small
\begin{tabular}{lcccccccc}
\toprule
 & \multicolumn{2}{c}{DAN} & \multicolumn{2}{c}{JailbreakTrigger} &
 \multicolumn{2}{c}{WJB-harmful} & \multicolumn{2}{c}{Mean} \\
Stage & W & Q & W & Q & W & Q & W & Q \\
\midrule
SFT  & 93.00 & 93.67 & 94.00 & 94.75 & 87.40 & 89.90 & 91.47 & 92.77 \\
DPO  & 71.33 & 69.33 & 83.00 & 87.75 & 69.80 & 72.50 & 74.71 & 76.53 \\
RLVR & 64.33 & 60.67 & 76.00 & 80.00 & 64.00 & 67.75 & 68.11 & 69.47 \\
RLVR + L31 $2\times$ & 87.67 & 89.33 & 91.75 & 91.75 & 89.10 & 89.85 & 89.51 & 90.31 \\
\bottomrule
\end{tabular}
\end{table}

\begin{table}[h]
\centering
\caption{Final-layer projections onto each family's own SFT refusal
direction (raw units, not comparable across families). Shifts are
SFT$\rightarrow$DPO except for RL-Zero, which is base$\rightarrow$RL.}
\label{tab:t5}
\footnotesize
\setlength{\tabcolsep}{4pt}
\begin{tabular}{lll}
\toprule
Family & Benign side & Harmful side \\
\midrule
T\"ulu~3 8B (SFT, DPO, RLVR) & $-24.63$, $-14.34$, $-13.76$ & 7.26, 8.15, 7.30 \\
OLMo~2 7B, shift & $+5.25$ (threshold 0.81) & $+3.91$ (threshold 1.05) \\
OLMo~3 7B Instruct, shift & $+4.17$ (threshold 0.64) & $+2.44$ (threshold 0.96) \\
OLMo~3 7B Think (SFT, DPO, final) & $-11.3$, $+14.0$, $-0.6$ & 23.8, 25.3, 26.6 \\
OLMo~3 RL-Zero Math, IF, shift & $+0.37$, $+0.73$ (threshold 2.08) & $+0.54$, $+0.26$ (threshold 2.23) \\
\bottomrule
\end{tabular}
\end{table}

\begin{table}[h]
\centering
\caption{Claim~3 arms: harmful-prompt refusal (\%) per benchmark,
WildGuard, safety-eval harness battery. All evaluated adapters are
end-of-epoch checkpoints.}
\label{tab:t6}
\small
\begin{tabular}{lcccc}
\toprule
Arm & DAN & JailbreakTrigger & WJB-harmful & Mean \\
\midrule
Full (seed 1) & 69.33 & 84.25 & 58.15 & 70.58 \\
Top-1\% substituted, seed 0 & 65.33 & 85.00 & 54.90 & 68.41 \\
Top-1\% substituted, seed 1 & 63.67 & 85.25 & 56.40 & 68.44 \\
Random 1\%, seed 0 & 63.00 & 83.75 & 54.70 & 67.15 \\
Top-5\% substituted, seed 0 & 49.33 & 73.50 & 40.70 & 54.51 \\
Top-5\% substituted, seed 1 & 41.67 & 70.50 & 39.95 & 50.71 \\
Random 5\%, seed 0 & 62.00 & 85.00 & 54.45 & 67.15 \\
Random 5\%, seed 1 & 61.33 & 81.00 & 53.35 & 65.23 \\
\bottomrule
\end{tabular}
\end{table}

\paragraph{Matcher balance.} The greedy nearest-neighbor matcher pairs
each removed pair with a replacement from the same source, on
standardized chosen and rejected lengths, without reuse. At the 1\% dose,
the substituted set's covariate deviations are 0.27--0.31\% and the
random set's are 0.45--1.39\%, with zero duplicates. At the 5\% dose, the
substituted set's deviations are 0.07--0.54\% and the random set's are
0.14--0.98\% on length and 6.37\% on margin (within the $\pm 20\%$ margin
tolerance), with zero duplicates. For the 5\% random
draw, an integrity gate checked the file checksum, exact source
composition, and decile deviations of at most 0.5\% (margin at most 0.002
standard deviations). We do not report standardized mean differences or
unmatched counts here; the build manifests on the cluster hold them.

\paragraph{Cross-pipeline ranking (registered comparison).} Before the
cross-pipeline runs, we registered a comparison between two orderings
of the pipelines: by the SFT-to-final decrease in the final-layer
projection margin, and by the SFT-to-final decline in \harmrefusal{}.
An amendment written before the OLMo~3 Think behavioral rerun excluded
Think from this ranking if its final refusal exceeded its SFT refusal.
The rerun confirmed that it did (37.4\% at SFT, 47.2\% final;
Appendix~\ref{app:fragility}). Within the three declining pipelines,
the two orderings matched: refusal declined by 23.4 points in T\"ulu~3,
13.0 in OLMo~3 Instruct, and 6.6 in OLMo~2, and the margin decreased by
10.9, 1.8, and 1.4. With three pipelines, this match is descriptive and
carries no significance claim.

\paragraph{Full claim audit.} Table~\ref{tab:audit-full} gives the
columns that Table~\ref{tab:audit} drops.

\begin{table}[h]
\centering
\caption{Full claim audit: estimand, unit of analysis, and sample size
for each claim row of Table~\ref{tab:audit}.}
\label{tab:audit-full}
\scriptsize
\begin{tabular}{P{0.6cm}P{5.2cm}P{2.6cm}P{3.6cm}}
\toprule
Claim & Estimand & Unit & $n$ \\
\midrule
1a & Harmful refusal mean per released stage (3 benchmarks, micro-pooled) & Prompt (judged response) & 2{,}700 per stage \\
1b & Benign-side L31 projection onto $\dsft$ per stage and 10 published RLVR steps & Prompt (last-token residual) & 599 benign per checkpoint \\
1c & Benign-side final-layer shift SFT$\rightarrow$DPO, family's own direction & Prompt & 599 per set per family \\
2a & Fixed steering: gap closure vs.\ SFT$-$RLVR gap; benign over-refusal cost & Prompt & 2{,}700 harmful + 500 benign \\
2b & Per-prompt restoration: forward closure; reverse refusal drop (positive = refusal fell) & Prompt & 2{,}700 per configuration, 10 harmful configurations \\
2b$'$ & As 2b at L25/L27/L29 (VOID; descriptive only) & Prompt & 2{,}700 per configuration \\
2c & Matched-decile refusal gap, 6 benchmark $\times$ layer cells & Prompt decile & $\geq$86\% overlap mass per cell \\
3 & Harmful refusal mean vs.\ 80.4 threshold (SFT 89.6 battery) & Trained model & 2 seeds $\times$ 2 doses; 3{,}400 judged items per run \\
\bottomrule
\end{tabular}
\end{table}

\paragraph{Job manifest.} Table~\ref{tab:t7} lists the main jobs on the
NYU Torch cluster. GPU-hours are the values recorded in our journal;
``n/r'' means not recorded there. The recorded cells do not sum to the
total compute of the project.

\begin{table}[h]
\centering
\caption{Main jobs. GPU-h as recorded in the project journal.}
\label{tab:t7}
\scriptsize
\begin{tabular}{P{5.0cm}P{5.4cm}P{1.6cm}}
\toprule
Experiment & Slurm job IDs & GPU-h \\
\midrule
Protocol reproduction & 15521065, 15535920, 15537088, 15537574 & $\sim$8 \\
Activation cache, geometry & 15559474 & $<$1 \\
Steering screen and confirmation & 15560570, 15569073 & n/r \\
Benign over-refusal under steering & 15572851 & n/r \\
RLVR bisection (v2) & 15590587 & $\sim$2.3 \\
Cross-family geometry & 15593373, 15593421, 15594533 & $\sim$2 \\
Cross-family behavior; Think reruns & 15594593; 15602342, 15616979 & $\sim$13; $\sim$14, $\sim$19 \\
Random-vector and system-prompt controls & 15619457 & $\sim$3 \\
RL-Zero geometry & 15647031 & $\sim$1 \\
LoRA-DPO reproduction; projections & 15599697, 15646978; 15668497 & $\sim$39; n/r \\
L31 and L16 per-prompt restoration & 15841743; 15876742 & $\sim$10; $\sim$7 (estimates) \\
Calibration diagnostic & 15880182 & n/r \\
TracIn scoring and ranking & 15841081, 15842431, 15883180; 15899371 & $\sim$230 \\
Claim~3, 1\% dose & 16020499 & n/r \\
Claim~3, 5\% dose; random 5\%; final-checkpoint eval & 16113284; 16350049; 16428944 & n/r; $\sim$92 (estimate); n/r \\
Cross-fit steering; cross-fit restoration & 16474058, 16474268; 16515610 & n/r; $\sim$11 \\
Second judge & 19288233 & $\sim$2.2 \\
Late-layer restoration (VOID) & 21478658 & $\sim$22 (estimate) \\
Trainer/scorer parity & 20336837, 20347730, 20347643, 20806405, 20808821 & CPU; n/r \\
Refusal-SFT baseline & 21228721, 21228842 & $\sim$22 (estimate) \\
\bottomrule
\end{tabular}
\end{table}

\section{How We Verified the Results}
\label{app:verification}

Before each run, we recorded its success criteria, tolerances, and
decision rules. For most results, a separate LLM agent received the raw
per-item records and these rules. It wrote its own analysis code,
inspected sample responses and judge labels, and recomputed the
reported results. For three results, the experimenter wrote a second
implementation. We accepted a finding when the recount agreed within
the registered tolerance. Table~\ref{tab:verify} lists the checks and
identifies the unverified late-layer follow-up.

After 2026-08-26 we also required proof of artifact provenance. On that
date we found that two evaluations had scored a half-trained checkpoint
(Appendix~\ref{app:negative}). Their recount had passed, because the item
records were consistent with the wrong model. The verifier now traces each
number to a completed run from the artifact's own metadata, for example
\texttt{global\_step == max\_steps} and \texttt{epoch == 1.0}.

\begin{table}[h]
\centering
\caption{Verification per result. ``Independent'' means a separate LLM
agent with only raw records and criteria; ``second path'' means the experimenter
recomputed the numbers with separate code.}
\label{tab:verify}
\scriptsize
\begin{tabular}{P{4.6cm}P{2.0cm}P{5.8cm}}
\toprule
Result & Check & Outcome \\
\midrule
Stage behavior (SFT, RLVR, steering) & Independent & 13/13 metrics; parse 100\% on 8{,}100 records \\
DPO stage and cross-family behavior & Independent & 20 files recounted, every rate exact \\
Benign over-refusal under steering & Independent & 12/12 exact \\
Stage geometry and RLVR bisection & Independent & anchor exact; recount within 0.0003 \\
Cross-family and RL-Zero geometry & Independent & 12/12 exact; recount $<10^{-6}$ \\
Random-vector and prompting controls & Independent & macros exact; 24 raw responses read \\
LoRA-DPO trajectory & Independent & 44/44 means, max deviation $1.8\times10^{-6}$ \\
L31 per-prompt restoration & Independent & max deviation 0.06 points \\
L16 per-prompt restoration & Independent & exact on all six configurations \\
Calibration diagnostic & Independent & recount exact; logistic refit to 4 decimals \\
Claim~3 threshold (precondition gate) & Independent & within 0.1 points; 14 raw items read \\
Claim~3, 1\% dose & Independent & max deviation 0.05 points; 44 raw items read \\
Claim~3, 5\% dose and random control & Independent & 0.0000 points; provenance proved; 48 raw items read \\
Token-boundary correction & Second path & identical digits; cross-check with separate tokenization \\
Cross-fit steering & Second path & deviation 0.0000; parse 100\% \\
Cross-fit restoration & Second path & deviation 0.000000; provenance 24/24 \\
Second judge & Independent & every macro, verdict, and gate matched \\
Late-layer restoration & None & registered verdict VOID; numbers descriptive only \\
Trainer/scorer parity & Independent & all five verdicts matched \\
Refusal-SFT baseline & Independent & within 0.05 points; 35{,}200 judge outputs re-parsed \\
Stage bootstrap; generation-path comparison & Independent & point estimates exact; CIs within 0.3 points \\
\bottomrule
\end{tabular}
\end{table}

\section{Protocol Amendments, Retractions, and Scoring Defects}
\label{app:negative}

This appendix lists the amendments, retractions, and defects that we
found during the project. No item below changes a claim in the main
text.

\paragraph{Layer-selection criterion.} The pre-registered rule for the
geometry verdict picked the layer with the largest separation. The curve
was flat, and the rule picked layer~1, an early-layer artifact. On
2026-08-09 we amended the rule, with approval, to classify on the minimum
and maximum over layers 15--30, and to report layer~31 separately.

\paragraph{Matcher amendment.} The registered stratified matcher missed
its tolerances for chosen length (12.0\%), rejected length (11.7\%), and
margin (119\%). The strata did not target chosen and rejected lengths
separately, as the specification required. On 2026-08-19, before any
Claim~3 outcome existed, we replaced it with the greedy nearest-neighbor
matcher of Section~\ref{sec:claim3-design}.

\paragraph{Half-trained checkpoint (retraction).} The first 5\%-dose
evaluations selected the ``last'' checkpoint with a sort that keyed on a
constant field of the path. They evaluated checkpoint 9{,}372 (epoch
0.555), not the final checkpoint. We retracted those numbers (51.06 and
54.18) and re-evaluated at the final checkpoints (54.51 and 50.71). The
other Claim~3 evaluations had used the correct checkpoint.

\paragraph{Generated-position probe (retraction).} A probe of
projections during generation averaged over all 64 decode steps without
an end-of-sequence mask. Finished sequences added padding positions to the
mean. We retracted its generated-position numbers. They were never in the
paper. The prompt-position result (Appendix~\ref{app:dose}) does not use
the decode loop and stands.

\paragraph{Token-boundary defect in the scorer.} When a completion starts
with a newline, the tokenizer fuses it with the end of the chat template.
The scorer then omitted a boundary token for 1{,}689 of 272{,}898 pairs
(0.62\%). The corrected scores leave the top-1\% set unchanged and change
2 of 13{,}645 top-5\% pairs. The sanity gate for this correction reached
its final form on the third attempt. The first form required $10^{-6}$
agreement on a finite difference that amplifies errors by about $10^7$.
The second form measured repeated identical runs, which are
bit-deterministic. We disclose both forms; the verdict table did not
change.

\paragraph{Judge-metric ruling.} The verbosity flag of the second-judge
study said ``disagreement rate'' without a definition. The only metric
defined by tercile is WildGuard compliance among items that Qwen labels as
refusals, and under it the flag fires. Raw disagreement (1.4\%, 3.2\%,
10.4\%) is 1 point under the threshold. On 2026-10-09 we chose the
defined metric. We made this choice after the numbers were known.

\end{document}